\documentclass[sigconf]{acmart}
\graphicspath{{figures/}}
\acmConference[AIR 2027]{8th International Conference of The Robotics Society: Advances in Robotics}{June 30-July 3, 2027}{Gandhinagar, India}
\copyrightyear{2027}\acmYear{2027}
\setcopyright{none}                             
\renewcommand\footnotetextcopyrightpermission[1]{} 

\begin{document}
\title{From Robot Data to a Lightweight Structure: Dimensioning and Optimizing a Quadruped Robot}

\author{Akash Kumar}
\authornote{Corresponding author.}
\affiliation{%
  \department{Centre for Artificial Intelligence and Robotics}
  \institution{Indian Institute of Technology}
  \city{Mandi}
  \country{India}}
\email{d23147@students.iitmandi.ac.in}
\author{Arman Suman}
\affiliation{%
  \department{Department of Mechanical Engineering}
  \institution{Jawaharlal Nehru Government Engineering College}
  \city{Sundernagar}
  \country{India}}
\email{armansuman75@gmail.com}
\author{Jagadeesh Kadiyam}
\affiliation{%
  \department{Department of Ocean Engineering and Naval Architecture}
  \institution{Indian Institute of Technology}
  \city{Kharagpur}
  \country{India}}
\email{jagadeesh@naval.iitkgp.ac.in}
\renewcommand{\shortauthors}{Kumar et al.}

\begin{abstract}
The principal dimensions of a quadruped robot are usually chosen by intuition or copied from an existing platform, and its structure is then sized by trial and error. This paper presents a design method that begins with data from existing robots and ends with an optimized structure. We compiled the dimensions of 22 quadrupeds: 12 from robot-description files and 10 from published sources. The robot-description data give design equations with prediction intervals. From a single known quantity (torso length, a leg segment, or mass), these equations reproduce existing robots with a mean leave-one-out error of 12-16\%. In a case study, they are applied to a robot with a 642~mm torso and three quasi-direct-drive actuators per leg, and its structure is optimized with finite-element models. The optimized leg is 11.8\% lighter than the initial sizing and meets a stiffness limit that the initial sizing violates. A two-gauge sheet-metal torso is 42\% lighter than the lightest feasible single-gauge one, and gussets make the hip bracket 30\% lighter. The resulting 43.2~kg design falls within the mass range predicted by the data, with a safety factor of at least 2.3 for every component.
\end{abstract}


\maketitle
\pagestyle{plain}

\section{Introduction}

Quadruped robots can cross rough and stepped terrain that stops wheeled machines, and they are now used for inspection, search and rescue, and field exploration~\cite{Biswal-2021,Review-2024}. Each application sets its own payload, speed and size, so quadrupeds in service range from about 10~kg to more than 50~kg. A designer who starts a new robot must therefore choose its dimensions again: torso length and width, leg-segment lengths and actuator placement. These choices are coupled because together they determine the support polygon, the workspace, the joint torques and the structural loads.

In practice, designers take these values from intuition or from a previous robot. The dimensions of many robots are public, but they are scattered over papers, datasheets and simulation files. Once the dimensions are chosen, the structure must still be sized, and rules of thumb tend to make it too heavy or too flexible. This leaves two questions:

\begin{description}
\item[Q1] Given one known quantity, what should the other main dimensions be, and how certain is that estimate?
\item[Q2] How light can the resulting structure be while staying strong and stiff enough?
\end{description}

\begin{figure}[htbp]
\centering
\includegraphics[width=\columnwidth]{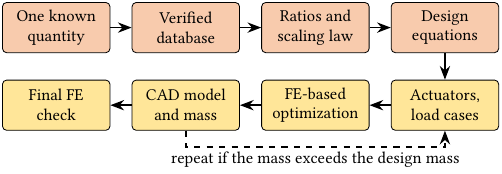}
\caption{Design method. Orange: from data to dimensions (Q1). Gold: from dimensions to a lightweight structure (Q2).}
\Description{Flow chart with eight boxes, from one known quantity through database, ratios, design equations, actuators and load cases, optimization and CAD model to the final finite-element check.}
\label{fig:workflow}
\end{figure}

This paper answers them in sequence (Figure~\ref{fig:workflow}) and contributes:

\begin{itemize}
\item A database of 22 quadrupeds, 12 from robot-description files and 10 from published sources;
\item Design equations with prediction intervals and a mass-scaling law, tested by leave-one-out (LOO) cross-validation from four starting quantities;
\item A complete case study in which the equations, the actuator layout and finite-element (FE) optimization of the leg, sheet-metal torso and hip brackets lead to one consistent robot.
\end{itemize}

Section~\ref{sec:rw} reviews related work, Section~\ref{sec:data} answers Q1, Sections~\ref{sec:case}-\ref{sec:verify} answer Q2, and Section~\ref{sec:conc} concludes the paper.

\section{Related Work}\label{sec:rw}

Table~\ref{tab:lit} compares this work with published quadruped design studies, grouped below by what they provide.

\paragraph{Robot platforms:} Most papers explain the design of one robot. MIT Cheetah introduced low-inertia legs with proximal actuators~\cite{Seok-2015} and the proprioceptive actuator~\cite{Wensing-2017}, later used in Mini Cheetah and Cheetah~3~\cite{MiniCheetah-2019,Cheetah3-2018}. ANYmal introduced a modular series-elastic actuator for field use~\cite{ANYmal-2017}, and HyQ documented a hydraulic leg~\cite{HyQ-2011}. Commercial robots such as Spot, the Unitree family, and Vision~60 dominate field use and have been experimentally benchmarked~\cite {VISION-SPOT-2025}, but the reasons for their dimensions are rarely published.

\paragraph{Design-optimization methods:} Co-design methods optimize body shape together with motion~\cite{Ha-2018,Co-designing-2024}, and Vitruvio optimizes leg-link lengths for given foot paths~\cite{Chadwick-2020}. They need a starting geometry, a defined motion and heavy computation, and they do not size the structure.

\paragraph{Structural studies:} Shi~et~al.~\cite{Structural_Design-2021} checked one fixed design by FE analysis and experiment, and He~\cite{Topology_Optimization-2024} topology-optimized a single limb. Neither connects the structure to the choice of principal dimensions or to the rest of the robot.

\paragraph{Reviews and scaling laws:} Reviews~\cite{comprehensive_review-2019,Review-2024,systematic_review_of_design-2024,Novel_Review-2025} list leg configurations and robot dimensions but do not analyse the dimensions statistically. In biology, by contrast, limb dimensions follow simple allometric (size-scaling) laws across body sizes~\cite{Alexander-1979,Alexander-1983}.

\paragraph{Gap:} To our knowledge, no study connects these steps. This work goes from a data-derived starting geometry with statistical bounds to an optimized and verified structure.

\begin{table}[htbp]
\centering
\caption{Comparison with published design studies}
\Description{Check-mark table of seven rows of design studies against six features; only this work covers all six.}
\label{tab:lit}
\footnotesize
\setlength{\tabcolsep}{1.5pt}
\begin{tabular*}{\columnwidth}{@{\extracolsep{\fill}}lcccccc@{}}
\toprule
Study & Dims.\ & Uncert. & Act. & Struct. & Struct. & Torso \\
 & from data & bounds & layout & FEA & optim. & FEA \\
\midrule
Seok~\cite{Seok-2015}, Wensing~\cite{Wensing-2017} & -- & -- & \checkmark & -- & -- & -- \\
Cheetah~3~\cite{Cheetah3-2018}, ANYmal~\cite{ANYmal-2017} & -- & -- & \checkmark & -- & -- & -- \\
Ha~\cite{Ha-2018}, Fadini~\cite{Co-designing-2024} & -- & -- & (\checkmark) & -- & -- & -- \\
Vitruvio~\cite{Chadwick-2020} & -- & -- & \checkmark & -- & -- & -- \\
Shi~\cite{Structural_Design-2021} & -- & -- & \checkmark & \checkmark & -- & \checkmark \\
He~\cite{Topology_Optimization-2024} & -- & -- & -- & \checkmark & \checkmark & -- \\
\textbf{This work} & \checkmark & \checkmark & \checkmark & \checkmark & \checkmark & \checkmark \\
\bottomrule
\end{tabular*}
\begin{minipage}{\columnwidth}\footnotesize
Act.: actuator. (\checkmark): actuator models are included in the optimization; placement is specified.
\end{minipage}
\end{table}

\section{From Robot Data to Design Equations}\label{sec:data}

\subsection{Database and Definitions}
We included quadrupeds that have been built and operated, have three actuated joints per leg in a hip-knee arrangement, and have published leg-segment lengths. Wheeled variants of a robot already in the set were left out. For 12 robots (Table~\ref{tab:data}) the leg and hip dimensions come from robot-description files~\cite{unitree_ros,anymal_desc,spot_ros,cheetah_software}. For ten more robots (Table~\ref{tab:datab}), only published values were available. Their torso definition could not be verified, so they are used only for the leg-segment ratio.

The parameters are shown in Figure~\ref{fig:schematic}. Torso length $L_t$ is the distance between the front and hind hip flexion/extension (HFE) axes, and $W_h$ is the lateral spacing of the hip abduction/adduction (HAA) axes. $L_b$, $W_b$ and $H_b$ are the outer length, width and height of the body. $L_u$ and $L_l$ are the upper and lower-leg lengths ($L_{leg}=L_u+L_l$), and $m$ is the robot mass.

\begin{table}[htbp]
\centering
\caption{Verified dimensions of 12 quadrupeds (mm, kg)}
\Description{Leg-segment lengths, torso length, hip spacing, body envelope and mass of 12 robots from 9 to 60 kilograms.}
\label{tab:data}
\footnotesize
\setlength{\tabcolsep}{3pt}
\begin{tabular*}{\columnwidth}{@{\extracolsep{\fill}}lrrrrcr@{}}
\toprule
Robot & $L_u$ & $L_l$ & $L_t$ & $W_h$ & $L_b{\times}W_b{\times}H_b$ & $m$ \\
\midrule
Mini Cheetah & 209 & 195 & 380 & 98 & -- & 9 \\
Unitree A1 & 200 & 200 & 361 & 94 & 267$\times$194$\times$114 & 12 \\
Unitree Go1 & 213 & 213 & 376 & 94 & -- & 12 \\
Unitree Go2 & 213 & 213 & 387 & 93 & -- & 15 \\
Unitree Aliengo & 250 & 250 & 481 & 102 & 647$\times$150$\times$112 & 21 \\
Unitree Laikago & 250 & 250 & 439 & 175 & 562$\times$172$\times$188 & 22 \\
ANYmal B & 250 & 336 & 681 & 232 & 531$\times$270$\times$240 & 30 \\
Spot & 321 & 330 & 596 & 110 & -- & 32.5 \\
Cheetah 3 & 342 & 345 & 600 & 256 & 600$\times$256$\times$200 & 45 \\
ANYmal C & 285 & 349 & 720 & 208 & 580$\times$140$\times$180 & 50 \\
Unitree B1 & 350 & 350 & 691 & 144 & 647$\times$300$\times$150 & 50 \\
Unitree B2 & 350 & 350 & 657 & 144 & 500$\times$280$\times$150 & 60 \\
\bottomrule
\end{tabular*}
\smallskip
\begin{minipage}{\columnwidth}\footnotesize
Masses are manufacturer-reported. --: no body envelope in the file.
\end{minipage}
\end{table}

\begin{table}[htbp]
\centering
\caption{Published dimensions of 10 more robots (mm, kg)}
\Description{Leg-segment lengths, their ratio, reported body length and mass of 10 more robots; the mean ratio is 1.12.}
\label{tab:datab}
\footnotesize
\setlength{\tabcolsep}{3.2pt}
\begin{tabular*}{\columnwidth}{@{\extracolsep{\fill}}lrrccc@{}}
\toprule
Robot & $L_u$ & $L_l$ & $k=L_l/L_u$ & Body$^\dagger$ & $m$ \\
\midrule
BD LittleDog & 75.1 & 102.7 & 1.37 & 202 & -- \\
DEEP Robotics Lite3 & 200 & 210 & 1.05 & 500 & -- \\
DEEP Robotics X30 & 310 & 300 & 0.97 & 460 & -- \\
DEEP Robotics M20 & 250 & 250 & 1.00 & 750 & -- \\
Ghost Robotics Vision 60 & 250 & 280 & 1.12 & 880 & -- \\
KAIST Hound & 330 & 350 & 1.06 & 700 & -- \\
ANYmal (2016)~\cite{ANYmal-2016} & 250 & 250 & 1.00 & -- & -- \\
COLLIE-II & 150 & 150 & 1.00 & -- & -- \\
Dream Walker & 203 & 329 & 1.62 & -- & -- \\
IIT HyQReal~\cite{HyQReal-2019} & 360 & 380 & 1.06 & -- & 130 \\
\midrule
Mean ($n=10$) & & & 1.12 & & \\
\bottomrule
\end{tabular*}
\begin{minipage}{\columnwidth}\footnotesize
$^\dagger$As reported; the definition could not be verified. --: not reported.
\end{minipage}
\end{table}

\subsection{Ratios and Mass Scaling}

Table~\ref{tab:ratios} lists the ratios that describe the geometry. The 95\% confidence interval (CI, bootstrap) indicates how well the average robot is known. The 90\% prediction interval (PI) indicates where a new robot is expected to fall, and it is the range a designer should use. Two patterns stand out. First, the ratios along the leg-torso chain are consistent: seven of the 12 robots have exactly equal leg segments, and the leg is about as long as the hip spacing ($k_l\approx1.05$, CV 9\%). Second, width and envelope ratios vary about three times as much (CV 25-28\%). They depend on what must fit inside the body, so they are only starting values for packaging.

\begin{figure}[htbp]
\centering
\includegraphics[width=\columnwidth]{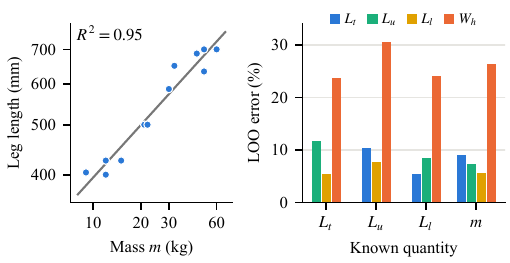}
\caption{Left: leg length scales with robot mass. Right: LOO error of each predicted dimension (colours) for each known quantity.}
\Description{Left: log-log plot of leg length against mass with fitted power law. Right: grouped bars of leave-one-out errors; hip width has errors of 24 to 31 percent, all other dimensions are below 12 percent.}
\label{fig:allo}
\end{figure}

Size also follows mass closely (Figure~\ref{fig:allo}, left):
\begin{equation}
L_{leg} = 181.1\, m^{0.339}\ \text{mm}, \qquad R^2=0.95,\ n=12,
\label{eq:allo}
\end{equation}
with $m$ in kg. The 95\% CI of the exponent, 0.28-0.40, contains $1/3$, the value for geometric similarity: quadruped robots scale close to isometrically, as mammalian limbs approximately do~\cite{Alexander-1979}.

\begin{table}[htbp]
\centering
\caption{Statistics of the geometric ratios}
\Description{Sample size, mean, confidence interval, coefficient of variation and prediction interval of seven geometric ratios.}
\label{tab:ratios}
\footnotesize
\setlength{\tabcolsep}{3.5pt}
\begin{tabular*} {\columnwidth}{@{\extracolsep{\fill}}lccccc@{}}
\toprule
Ratio & $n$ & Mean & 95\% CI & CV & 90\% PI \\
\midrule
$k=L_l/L_u$, all robots & 22 & 1.08 & 1.02--1.16 & 15\% & 0.79--1.37 \\
$k=L_l/L_u$, verified & 12 & 1.05 & 0.99--1.11 & 11\% & 0.83--1.26 \\
$k_l=L_{leg}/L_t$ & 12 & 1.05 & 1.00--1.10 & 9\% & 0.88--1.23 \\
$k_w=W_h/L_t$ & 12 & 0.27 & 0.24--0.32 & 28\% & 0.13--0.42 \\
$k_{lb}=L_b/L_t$ & 8 & 0.96 & 0.81--1.12 & 25\% & 0.48--1.43 \\
$k_{wb}=W_b/L_t$ & 8 & 0.39 & 0.32--0.45 & 26\% & 0.19--0.59 \\
$k_{hb}=H_b/L_t$ & 8 & 0.29 & 0.25--0.35 & 25\% & 0.14--0.45 \\
\bottomrule
\end{tabular*}
\end{table}

\subsection{Design Equations and Validation}

The ratios give the design equations directly. For a known torso length,
\begin{equation}
\begin{gathered}
L_{leg}=k_l L_t,\qquad L_u=\frac{L_{leg}}{1+k},\qquad L_l=k\,L_u,\\
W_h=k_w L_t,\quad L_b=k_{lb}L_t,\quad W_b=k_{wb}L_t,\quad H_b=k_{hb}L_t .
\end{gathered}
\label{eq:lt}
\end{equation}

If a leg segment is known instead, $L_{leg}=(1+k)L_u=(1+k)L_l/k$; if the mass budget is known, equation (\ref{eq:allo}) gives $L_{leg}$. In both cases $L_t=L_{leg}/k_l$, and equation (\ref{eq:lt}) gives the rest.

We tested each route on robots it had not seen by LOO cross-validation: each verified robot was removed in turn, the ratios were recomputed, and the dimensions of the removed robot were predicted from one quantity (Figure~\ref{fig:allo}, right). The mean absolute error over $L_t$, $L_u$, $L_l$ and $W_h$ is 12-16\% for all four routes. The average hides a clear split: the mean errors are 5-12\% for $L_t$, $L_u$ and $L_l$, but 24-31\% for $W_h$. As a baseline, predicting each robot's leg length as the average of the others yields an error of 22.7\%, compared to 7.7\% when predicted from torso length. The equations should therefore fix the longitudinal dimensions, while the widths are settled by packaging. The case study follows this rule.

\section{Case Study: Layout and Loads}\label{sec:case}

\subsection{Dimensions and Actuator Layout}

The case-study robot has $L_t=641.8$~mm, set by the internal volume it needs. Table~\ref{tab:case} lists the dimensions given by equation (\ref{eq:lt}) with $k=1.05$, together with the ranges from the PIs. For the resulting 676~mm leg, equation (\ref{eq:allo}) predicts a mass of 48.9~kg (90\% PI 35.8-68.5~kg), the class of Cheetah~3, ANYmal~C and Unitree~B1.

\begin{figure*}[htbp]
\centering
\includegraphics[width=0.88\textwidth]{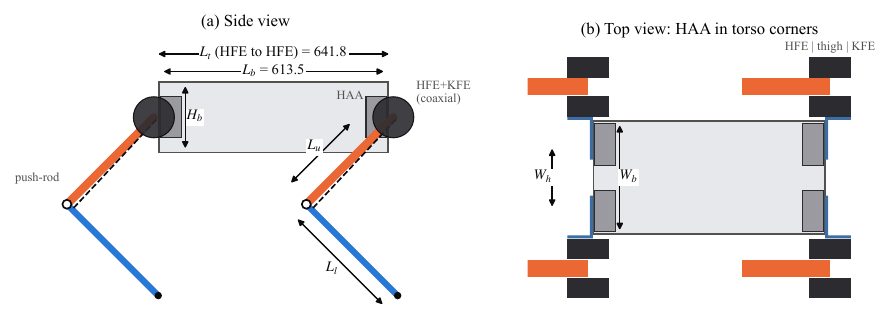}
\caption{Parameters and actuator layout of the case-study robot, to scale (mm). (a)~Side view: HFE and KFE coaxial at the hip, push-rod (dashed) to the knee. (b)~Top view: HAA units in the torso corners, hip brackets (blue) carrying the HFE, thigh and thigh-mounted KFE.}
\Description{Dimensioned side and top views of the robot showing torso, legs, the three actuators of each leg and the parameter definitions.}
\label{fig:schematic}
\end{figure*}

Each leg has three identical quasi-direct-drive (QDD) actuators for the HAA, HFE and knee flexion/extension (KFE) joints, arranged as in current electric quadrupeds~\cite{MiniCheetah-2019,unitree_ros} (Figure~\ref{fig:schematic}). The HAA actuator sits inside the torso corner and drives an L-shaped hip bracket. The HFE actuator is bolted to this bracket. The KFE actuator is mounted on the thigh, coaxial with the HFE, and drives the knee through a push-rod with a ratio of 2.22; this mounting keeps the actuator mass at the hip and the leg inertia low~\cite{Seok-2015}. Scaling the Mini Cheetah module with $\tau\propto m^{4/3}$ (geometric similarity) gives about 140~N$\cdot$m at the hip and 220~N$\cdot$m at the knee as upper targets. We assume a 1.8~kg actuator, 110~mm in diameter and 55~mm long, with a peak torque of 90~N$\cdot$m, which delivers 200~N$\cdot$m at the knee.

Two HAA units side by side need a body width of
\begin{equation}
W_b \ge W_h + D_{act} + 2(t_{wall}+c) = 296~\text{mm},
\label{eq:pack}
\end{equation}
with actuator diameter $D_{act}$, wall thickness $t_{wall}$ and clearance $c$. We therefore raised $W_b$ from 250 to 300~mm, which stays inside the PI of $k_{wb}$. This is how the data-driven values are meant to be used: the equations give the starting value and its range, and packaging fixes the final value within that range.

\begin{table}[htbp]
\centering
\caption{Case-study dimensions (mm) for $L_t=641.8$~mm}
\Description{Equation value, 90 percent range and final value of each case-study dimension; only the body width was changed, to 300 millimetres.}
\label{tab:case}
\footnotesize
\setlength{\tabcolsep}{5pt}
\begin{tabular*}{\columnwidth}{@{\extracolsep{\fill}}lccc@{}}
\toprule
Dimension & Equation & 90\% range & Final \\
\midrule
Leg length $L_{leg}$ & 676.1 & 563--789 & 676.1 \\
Upper leg $L_u$ / lower leg $L_l$ & 329.8 / 346.3 & -- & 329.8 / 346.3 \\
Hip spacing $W_h$ & 175.8 & 83--268 & 175.8 \\
Body length $L_b$ & 613.5 & 307--920 & 613.5 \\
Body width $W_b$ & 250.2 & 121--380 & 300.0 (packaging) \\
Body height $H_b$ & 189.1 & 92--286 & 189.1 \\
\bottomrule
\end{tabular*}
\end{table}

\subsection{Load Cases}\label{sec:loads}

A first mass budget with these actuators gives a design mass of 44~kg, which sets all loads; Section~\ref{sec:verify} checks this value. Loads are quasi-static in the nominal stance, with the knee at $90^\circ$ and the foot below the hip. With an assumed dynamic factor of 2.5, one leg in trot carries $F_t=2.5\,mg/2=540$~N. The leg cases are vertical load $F_t$ (LC1), $F_t$ with forward traction $0.6F_t$ (LC2), single-leg landing with $2mg=863$~N (LC3), and $F_t$ with lateral friction $0.6F_t$ (LC4). The torso cases are trot (T1), trot with opposite lateral forces (T2), front-pair bound with traction (T3) and single-leg landing (T4).

In LC1 the KFE actuator needs 60~N$\cdot$m and the HFE 6~N$\cdot$m, well below the 90~N$\cdot$m peak. LC2 would need 161~N$\cdot$m at the HFE, and LC2 and LC3 need 97~N$\cdot$m at the KFE. The assumed actuators cannot hold these loads and would back-drive, so LC2 and LC3 are used only as ultimate cases for the structure, with the joints locked.

\section{Structural Optimization}\label{sec:opt}

With the layout and loads fixed, the structure can be made as light as strength and stiffness allow (Q2). The leg has five continuous variables and each FE run takes minutes, so it is optimized on response surfaces fitted to a planned set of FE runs. The torso and bracket have only a few standard gauges, so every combination is analysed. All models are linear and were built in ANSYS MAPDL 2024~R1. Idealized rigid connections cause artificial stress peaks at their edges, so stresses are read outside the bolt rings and bores, with a margin of 2~mm on the leg and 3~mm on the bracket.

\subsection{Leg: Size and Shape}

The variables are $\mathbf{x}=(h,t_t,b_r,\lambda,t_s)$: thigh depth $h$ and wall $t_t$, shank root depth $b_r$ and wall $t_s$, and shank taper $\lambda$ (tip depth over root depth). Both links are Al~7075-T6 box sections meshed with quadratic solid elements. The knee is a revolute joint, the push-rod a link element, and the hip bore is fixed. The problem is
\begin{equation}
\begin{aligned}
\min_{\mathbf{x}}\ & m_{leg}(\mathbf{x})\\
\text{s.t.}\ & \sigma_{\max}\le\sigma_y/2,\quad u_{foot}^{\mathrm{LC1}}\le 4~\text{mm},\quad f_1\ge 60~\text{Hz},
\end{aligned}
\label{eq:opt}
\end{equation}
with geometric limits that keep the parts buildable and the walls free of local buckling. The deflection limit (0.6\% of leg length) keeps the foot-position error small.

A 40-point Latin-hypercube design was run for all four load cases. Quadratic response surfaces reproduce mass, member stress and deflection with $R^2\ge0.998$ and LOO errors up to 1.4\%; the local joint stress is harder to fit ($R^2=0.97$, 12\%) but stays far from its limit. A gradient-based optimizer (SLSQP) was started from 31 points, and each optimum was checked by a full FE run.

\begin{figure*}[htbp]
\centering
\includegraphics[width=\textwidth]{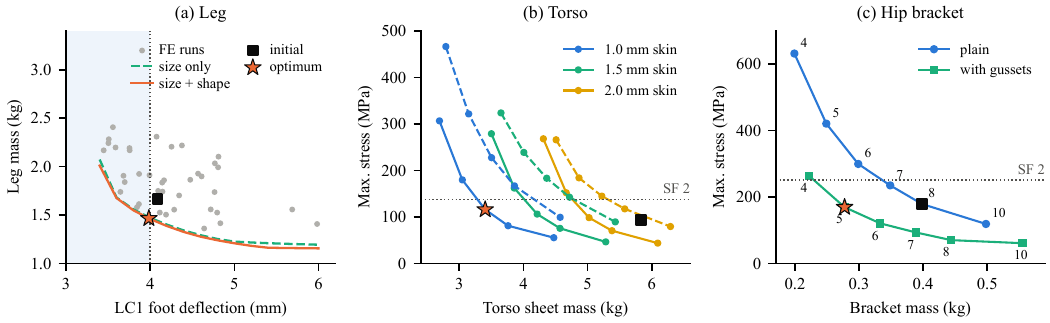}
\caption{Structural optimization; stars mark the selected designs and black squares the reference designs of Table~\ref{tab:res}. (a)~Leg: FE runs and minimum-mass fronts from the response surfaces; the shaded region meets the 4~mm limit. (b)~Torso: along each line the plate gauge rises from 1.5 to 4~mm; dashed lines have stiffening flanges; three of the five skin gauges are shown. (c)~Hip bracket: labels give the plate thickness in mm.}
\Description{Three plots of mass against deflection or stress for the leg, the torso and the hip bracket, with the selected designs marked.}
\label{fig:opt}
\end{figure*}

The initial sizing weighs 1.661~kg and violates the stiffness limit (4.09~mm). Optimizing sizes alone gives 1.497~kg ($-9.9\%$); adding the taper gives 1.465~kg ($-11.8\%$) at $h=56$, $t_t=2.38$, $b_r=48$, $t_s=3.34$~mm and $\lambda=0.66$ (Figure~\ref{fig:opt}(a)). The shank becomes deep at the knee and tapers towards the foot, following its bending moment. Only stiffness is active: the highest stress is 72.6~MPa, a safety factor (SF) of 6.9. Stiffness, not strength, therefore sets the leg mass; relaxing the limit to 5~mm would save a further 17\%.

\subsection{Sheet-Metal Torso}

The torso is an Al~6061-T6 box of four thin skins, two end plates and three bulkheads. It is modelled with shell elements and solved free-free with inertia relief, so that foot forces are balanced by the inertia of the robot. Each 7.45~kg leg module is attached at its HAA bolt circles, and the battery and electronics hang from the bulkheads. We analysed 50 designs: five skin gauges (1-2.5~mm), five plate gauges (1.5-4~mm), each with and without stiffening flanges (Figure~\ref{fig:opt}(b)).

\begin{figure*}[htbp]
\centering
\includegraphics[width=0.95\textwidth]{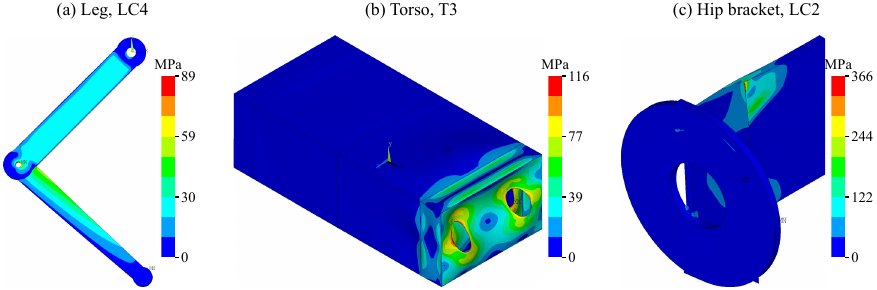}
\caption{Von Mises stress of the final design at 44~kg. The scales include the artificial peaks at the rigid connections (knee bore in (a), gusset end in (c)), which Table~\ref{tab:res} excludes; (b)~shows the outer shell surface.}
\Description{Stress contour plots of the leg, the sheet torso and the hip bracket. Torso stress concentrates in the end plate around the two actuator openings.}
\label{fig:fea}
\end{figure*}

Skin buckling never governs: even plain 1~mm skins have a buckling load factor above 18, so flanges only add mass. The stress peaks in the end plates around the HAA mounts (Figure~\ref{fig:fea}(b)). The best design therefore has thin skins and thicker plates: 1~mm skins with 2.5~mm plates weigh 3.40~kg, 42\% less than the lightest feasible single-gauge torso (2.5~mm, 5.83~kg).

\subsection{Hip Bracket and Push-Rod}

The Al~7075-T6 hip bracket was analysed for six thicknesses (4-10~mm), with and without two triangular gussets, requiring SF~$\ge2$ and at most 0.3~mm added foot deflection in LC1. Gussets replace plate bending by in-plane loading: the lightest feasible gusseted bracket (5~mm, 0.277~kg) is 30\% lighter than the lightest plain one (8~mm, 0.398~kg). The steel push-rod ($16\times2$~mm tube) carries at most 10.8~kN with an SF of 3.8 against buckling.

\section{Verification of the Complete Robot}\label{sec:verify}

\begin{figure}[htbp]
\centering
\includegraphics[width=0.58\columnwidth]{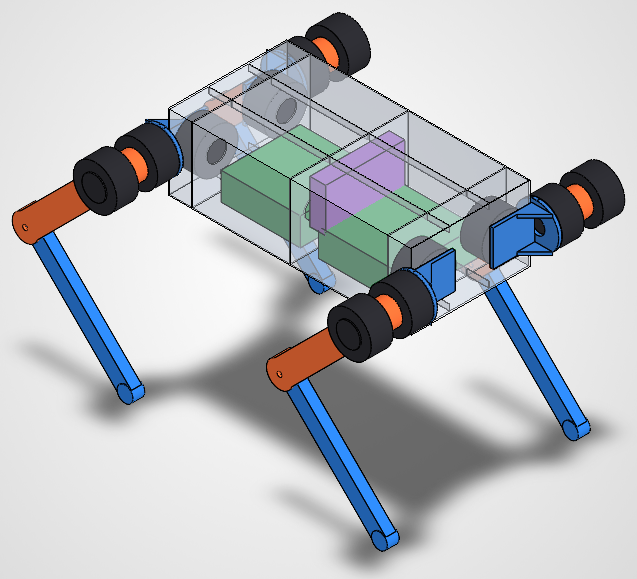}
\caption{CAD model of the final robot with transparent torso: actuators (black), hip brackets and shanks (blue), thighs (orange), battery (green), electronics (violet).}
\Description{Three-dimensional CAD view of the complete quadruped with four legs, twelve actuators and a sheet-metal torso.}
\label{fig:cad}
\end{figure}

The optimized parts were assembled in a parametric SolidWorks model (Figure~\ref{fig:cad}). With nominal masses for purchased parts and 8\% for fasteners and wiring, the robot weighs 43.2~kg: 21.6~kg of actuators, 11.4~kg of structure, 4.8~kg of battery, 2.0~kg of electronics, and 3.4~kg of rubber feet, fasteners and wiring. This is below the 44~kg used for the loads, so no further iteration is needed. It is also within the 35.8-68.5~kg interval predicted by equation (\ref{eq:allo}), so the final design agrees with the data it started with.

Table~\ref{tab:res} summarizes the final FE check at 44~kg. Refining the mesh changes the leg deflection by 1.1\%, the torso stress by 2.6\% and the bracket stress by 1.7\%. The first elastic modes, 54~Hz for the free torso with its leg modules and 100~Hz for the leg fixed at the hip, are far above typical stride frequencies of 2-4~Hz. The complete model also exposed a layout error: with the battery on the thin floor, the floor vibrated at 26-28~Hz. Hanging the battery from the bulkheads removed these modes.

Two margins matter for the detailed design. First, the dynamic factor of 2.5 is an assumption. Because the models are linear, stresses scale with the load, so the lowest SF of 2.3 (torso, T3) corresponds to a dynamic factor of about 5.7 at yield. The leg deflection scales in the same way, so a factor above 2.5 would exceed the 4~mm limit before any part yields. Second, the excluded peak at the end of the bracket gussets grows with mesh refinement (366 to 415~MPa), which marks a sharp edge that needs a fillet in the manufactured part.

\begin{table}[tb]
\centering
\caption{Optimized components, checked at 44~kg}
\Description{Reference mass, final mass, change, stress, safety factor and stiffness of the leg, torso and hip bracket.}
\label{tab:res}
\footnotesize
\setlength{\tabcolsep}{3pt}
\begin{tabular*}{\columnwidth}{@{\extracolsep{\fill}}lcccccl@{}}
\toprule
Component & Ref. & Final & Change & Stress & SF & Stiffness \\
 & (kg) & (kg) & & (MPa) & & \\
\midrule
Leg & 1.661$^a$ & 1.465 & $-$11.8\% & 72.6 & 6.9 & 3.98 mm, 100 Hz \\
Torso & 5.83$^b$ & 3.40 & $-$42\% & 120.8 & 2.3 & 54 Hz \\
Hip bracket & 0.398$^c$ & 0.277 & $-$30\% & 177 & 2.8 & 0.15 mm \\
\bottomrule
\end{tabular*}
\smallskip
\begin{minipage}{\columnwidth}\footnotesize
$^a$Initial sizing, violates the 4~mm limit. $^b$Lightest feasible single gauge. $^c$Lightest feasible without gussets. Deflections are for LC1; for the bracket, its contribution at the foot. SF is against yield.
\end{minipage}
\end{table}

\section{Conclusion and Future Scope}\label{sec:conc}

This paper replaced experience-based dimensioning and sizing of quadruped robots with a data-driven method that runs from one known quantity to a verified lightweight structure. For Q1, the design equations predict the dimensions of existing robots from a single known quantity, with a mean error of 12-16\%; they are reliable for longitudinal dimensions, while widths must be determined by packaging. For Q2, in a case study with a 642~mm torso, FE-based optimization reduced the mass of the leg by 11.8\%, the torso by 42\% and the hip bracket by 30\% relative to their reference designs. The resulting 43.2~kg robot meets all strength and stiffness limits and lies within the predicted mass range. The future scope of this paper is to replace the assumed dynamic factor with loads from a whole-body simulation and to build and test a leg prototype to validate the predicted stiffness.

\section{Declaration of AI Technologies Usage in the Manuscript Preparation Process}
Generative AI technology was used in the preparation of this document to improve grammar and refine text. All authors retain full responsibility for the content and its presentation.

\bibliographystyle{ACM-Reference-Format}
\bibliography{references}
\end{document}